%% file: main.tex
\documentclass[letterpaper]{article} 
\usepackage{aaai2027}  
\usepackage[hyphens]{url}  
\usepackage{graphicx} 
\usepackage{natbib}  
\usepackage{caption} 
\usepackage{algorithm}
\usepackage{algorithmic}

\usepackage{newfloat}
\usepackage{listings}
\DeclareCaptionStyle{ruled}{labelfont=normalfont,labelsep=colon,strut=off} 
\floatstyle{ruled}
\newfloat{listing}{tb}{lst}{}
\floatname{listing}{Listing}

\usepackage{booktabs}

\input{math_commands}

\input{format_commands}

\usepackage{amsmath}
\usepackage{fdsymbol}
\usepackage[nomath,notextcomp]{stix2}
\usepackage{xcolor}
\usepackage{transparent}

\title{Pretraining Loss Landscape Predicts Downstream Task Performance of Instruction-tuned and Quantized Large Language Models}
\author{
    Gennaro Gala, 
    Johannes C. Thiele, 
    Xin Wang
}
\affiliations{
    Axelera AI\\ 
    \texttt{(gennaro.gala|johannes.thiele|xin.wang)@axelera.ai}
}

\begin{document}

\maketitle

\input{abstract}
\input{intro}
\input{methods}

\input{results}
\input{related}

\input{discussions}

\section{Acknowledgments}

This work is supported by the European Union through the European High Performance Computing Joint Undertaking (EuroHPC JU) under Grant 101202459 (DARE-SGA1).

\bibliography{refs}

\input{appendices}

\end{document}

%% file: math_commands.tex
\usepackage{amsmath,amsfonts,bm}
\usepackage{mathtools}

\def\eqref#1{equation~\ref{#1}}

\def\1{\bm{1}}

\def\ve{{\bm{e}}}

\def\vg{{\bm{g}}}

\def\vw{{\bm{w}}}

\def\mH{{\bm{H}}}

\DeclareMathAlphabet{\mathsfit}{\encodingdefault}{\sfdefault}{m}{sl}
\SetMathAlphabet{\mathsfit}{bold}{\encodingdefault}{\sfdefault}{bx}{n}

\def\gS{{\mathcal{S}}}

\def\sR{{\mathbb{R}}}

\newcommand{\norm}[1]{\left\lVert#1\right\rVert}

\newcommand{\transpose}{^\top}

\newcommand{\mse}{\mathrm{MSE}}

\newcommand{\snr}{\mathrm{SNR}}

%% file: format_commands.tex
\makeatletter
\renewcommand{\paragraph}{%
  \@startsection{paragraph}{4}%
  {\z@}{0.25ex \@plus 0.25ex \@minus .5ex}{-1em}%
  {\normalfont\normalsize\bfseries}%
}
\makeatother

\newcommand{\pt}{\ensuremath{\mdlgblkcircle}}
\newcommand{\itu}{\ensuremath{\mdlgblkdiamond}} 

\definecolor{mycolor}{RGB}{255,128,0}

\newcommand{\fp}[1]{\transparent{0.75}{\textcolor{black}{#1}}\transparent{1.0}} 
\newcommand{\rtn}[1]{\transparent{0.5}{\textcolor[HTML]{E50000}{#1}}\transparent{1.0}} 
\newcommand{\gptq}[1]{\transparent{0.5}{\textcolor[HTML]{15B01A}{#1}}\transparent{1.0}} 


%% file: abstract.tex
\begin{abstract}

Scaling laws reliably predict pretraining loss of large language models (LLMs).  
But before deployment, they are often subject to post-training alignment and quantization, which is known to introduce substantial drifts in parameter space, leading to high variability in downstream task performances uncorrelated with the drifted pretraining loss. 
This makes the outcome of model quantization after post-training alignment highly unpredictable in practice, regressing from predictable scaling back to repetitive trial-and-error. 
Here we ask whether measurements of pretraining loss contained extra information about how well instruction-tuned and quantized LLMs would perform in downstream tasks. 
By means of a systematic empirical study, we show that, though the pretraining loss value itself does not explain downstream task performances, the local loss landscape, to a notably high degree, does.  
Our findings suggest the existence of implicit, yet easy-to-measure, higher-order pretraining loss landscape features that predict downstream task performance of post-training optimized and quantized LLMs within a model family. 



\end{abstract}

%% file: intro.tex
\section{Introduction}
\label{sec:introduction}

Modern deployment of large language models (LLMs) involves nontrivial transformations after pretraining, including instruction-tuning \citep{ouyang2022training}, safety alignment \citep{bai2022constitutional}, knowledge distillation from a larger teacher \citep{hsieh2023distilling}, and model compression techniques such as quantization \citep{frantar2022gptq, xiao2023smoothquant}.  
These post-training procedures, while essential for improving downstream performance or runtime efficiency, inevitably introduce substantial drifts in parameter space \citep{wortsman2022model, ilharco2022editing}.  
Such deviations from the pretraining weights, by principle, result in an increase in the pretraining loss, because the pretraining loss is explicitly minimized by stochastic gradient descent to good convergence.  
This naturally leads to a misalignment between the explicit pretraining loss and implicit post-training objectives: lower pretraining loss no longer means better downstream task performances.  

Furthermore, this misalignment results in quantitative uncertainty. 
Though pretraining loss of well-trained LLMs follows predictable scaling laws~\citep{kaplan2020scaling, hoffmann2022training}, the subsequent increase in pretraining loss incurred by post-training procedures does not bear direct correlation with downstream task performances. 
For instance, instruction-tuning typically improve, while quantization usually degrade, downstream task performances, though both of them often times lead to commensurate increase in pretraining loss. 
Thus, the pretraining loss is no more predictive of real-world model quality, destroying the beneficial certainty due to the pretraining scaling law as practical guidance.  

\begin{figure}[!t]
  \centering
  \includegraphics[width=0.625\columnwidth]{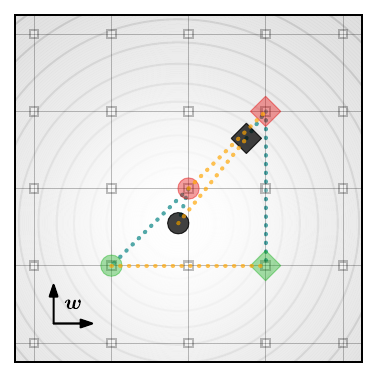}
  \caption{
  \textbf{A cartoon illustration of post-training transformations in a 2D parameter space.}
  Full-precision pretrained weights $\vw_\text{pt}$ are the black circle (\fp{\pt}), which lies at the bottom of a local loss basin (gray contour map) due to good convergence by gradient descent.
  A post-training instruction-tuning process---represented by ``{\textcolor{orange}{$\cdots$}}''---moves the model full-precision weights to $\vw_\text{it}$ (\fp{\itu}).
  Post-training weight quantization---represented by ``{\textcolor{teal}{$\cdots$}}''---leads to certain vertices of the quantization grid, either na\"ively to the nearest (\rtn{\pt}, \rtn{\itu}), or through further optimization such as GPTQ to other grid points (\gptq{\pt}, \gptq{\itu}) in the neighborhood.
  Displacements between pretraining and instruction-tuned counterparts after quantization are also illustrated by ``{\textcolor{orange}{$\cdots$}}''. 
  }
  
  \label{fig:cartoon}
\end{figure}

Does the pretraining loss landscape after post-training procedures shed any light on downstream task performances?  
Recent work suggested that, despite the lack of predictive power of the pretraining loss value itself, certain properties of the local loss landscape, particularly flatness thereof, contain significant amounts of information about downstream task performances \citep{liu2023same, tay2021scale, chen2025unveiling, ahn2023escape, bach2025curvature, liu2025quantization}.  

Instead of raising and testing specific hypotheses of explicit geometric features of the local loss landscape (\emph{e.g.} flatness) correlated with downstream task performances, here we attempt to identify these predictive loss landscape features in a data-driven manner, through a systematic empirical study.  
Our findings suggest that higher-order properties of the pretraining loss landscape contain predictive information that survives post-training instruction-tuning and quantization.


\paragraph{Contributions.}
Our contribution is twofold. 
First, we present a computationally efficient technique for measurement of high-order local pretraining loss landscapes of LLMs through random radial perturbation. 
Second, we show, in a data-driven manner, that these measured loss landscape features carry substantial information about downstream task performances across a neighborhood of parameter space including instruction-tuned and quantized LLMs.   


%% file: methods.tex
\section{Methods}
\label{sec:methods}

\begin{figure}[!b]
  \centering
  \includegraphics[scale=1.0]{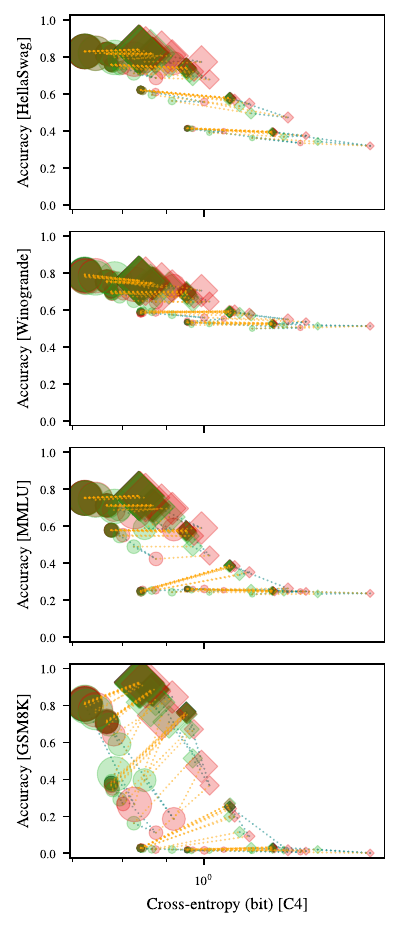}
  \caption{\textbf{After instruction-tuning and post-training quantization, pretraining loss values (cross-entropy) and downstream task performances (accuracy) lack predictive relationship}. 
  Data shown for all Gemma 3 models.  
  Legend consistent with Figure~\ref{fig:cartoon}; symbol sizes encode model size. 
  }
  \label{fig:scatter}
\end{figure}

\begin{figure*}
  \centering
  \includegraphics[scale=1.0]{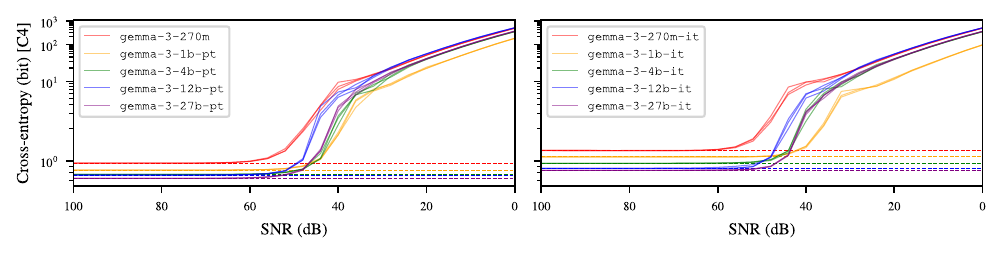}
  \caption {
  \textbf{The radial loss landscape of pretrained and instruction-tuned models is highly consistent across random perturbation directions}: the loss landscape is approximately radially symmetric (or ``typical'') in high-dimensional parameter space.
  For each model, the radial loss landscape is measured along 3 independently sampled random directions (solid lines), which exhibit highly consistent behavior, with the curves nearly overlapping for each model; dashed lines mark original losses. 
  }
  \label{fig:typical-radial-loss-landscape}
\end{figure*}

\begin{figure}[!b]
  \centering
  \includegraphics[scale=1.0]{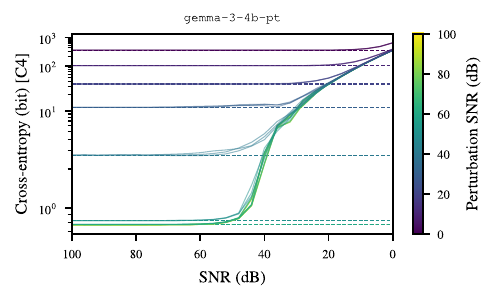}
  \caption {
  \textbf{Typicality of radial loss landscape persists with weight perturbations.}
  Using \texttt{gemma-3-4b-pt} as an example, we show that the typical local loss landscape of randomly perturbed weights (3 independent samples for each) is also highly radially symmetric.  
  }
  \label{fig:typical-radial-loss-landscape-pertub}
\end{figure}

\subsection{Models, tasks and metrics}


We choose to experiment with the Gemma 3 family of open-weight models~\citep{Kamath2025Gemma3T}, spanning 2 orders of magnitude in model scale, from 270M to 27B in parameter count; at each scale, a pretrained model comes with an instruction-tuned counterpart. 
Models are obtained from Hugging Face hub~\citep{wolf2020transformers}.  
Only the language component is studied when the model is multi-modal.  

Pretraining loss is taken as the byte-wise cross-entropy in next-token prediction, also known as \texttt{bits\_per\_byte}, a metric independent from the choice of tokenizer.\footnote{Though perplexity is commonly used as a proxy of pretraining loss, it is dependent on the tokenization mechanism, thus inappropriate in comparing models with different tokenizers.}
Evaluation of pretraining loss is on the validation split of the C4 English data set (\texttt{allenai/c4}), over the first 256 examples.  
We evaluate the models on 4 downstream tasks, HellaSwag~\citep{zellers2019hellaswagmachinereallyfinish}, Winogrande~\citep{sakaguchi2019winograndeadversarialwinogradschema}, MMLU~\citep{hendrycks2021measuringmassivemultitasklanguage} and GSM8K~\citep{cobbe2021trainingverifierssolvemath}, and report the accuracy metric (for GSM8K the flexible exact match is used as accuracy). 
All metric evaluations are performed by using the Eleuther AI \texttt{lm-eval} harness~\citep{eval-harness}.  
All experiments are run on Nvidia H200 GPUs. 

\subsection{Post-training weight quantization}

We quantize pretrained model weights to 5 standard data types, \texttt{int8}, \texttt{int4}, \texttt{mxfp8} (\texttt{e4m3} configuration), \texttt{mxfp6} (\texttt{e3m2} configuration) and \texttt{mxfp4} (\texttt{e2m1} configuration).  
Integer formats are in per-channel symmetric configuration, calibrated to the maximum absolute value of each channel.  
All MXFP data types are at block size of 32~\citep{rouhani2023microscalingdataformatsdeep}.  

We employ GPTQ~\citep{frantar2022gptq} as a further post-training quantization optimization, at a block granularity of 128, and with its damping hyperparameter optimized through grid search~\citep{xu2024scalinglawsposttraining, xu2025understandingdifficultylowprecisionposttraining}.  
GPTQ is conducted using 128 sequences of length 8,192 from the training split of Wikitext-2~\citep{merity2017pointer}. 

\subsection{Typical radial loss landscape measurement}
\label{sec:methods-typical-radial-loss-landscape}

For any model, denote by $\vw \in \sR^N$ a vectorized collection of all weights, at a total weight count of $N$. 
Let $\ell: \sR^N \rightarrow \sR$ be the pretraining loss function. 
The local loss landscape can then be characterized by $\ell(\vw + \Delta \vw)$ as a function of perturbation $\Delta \vw$ in the parameter space.
As will be established in Section~\ref{subsec:typical-loss-landscape}, the loss landscape in high-dimensional parameter space tends to have a high degree of radial symmetry in a dominantly large subspace, \emph{i.e.} the loss is highly similar along any statistically typical random directions, making it a function of the magnitude of displacement only.  
Thus, the \emph{typical radial loss landscape} can be faithfully captured by simply measuring $\ell(\vw + \Delta \vw)$ at $\Delta \vw = \lambda \hat\ve$, where $\lambda = \norm{\Delta \vw} \in \sR^+$ and $\hat\ve \sim \gS^{N-1}$ is a random unit vector uniformly sampled from the $N$-dimensional unit sphere. 

Instead of absolute $\Delta \vw$, we use a relative measure, signal-to-noise ratio ($\snr$), to represent the relative magnitude of perturbation to $\vw$ on a logarithmic scale, i.e.
\begin{equation}
\label{eq:snr}
    \snr(\Delta \vw; \vw) = 20 \log_{10} \frac {\norm{\vw}} {\norm{\Delta \vw}} .
\end{equation}
Note that $\snr \rightarrow \infty$ upon zero perturbation.  
For brevity, we write the typical pretraining loss at $\snr$ in dB as $\ell_\snr(\vw)$; the loss at $\vw$ with no perturbation is thus $\ell_\infty(\vw)$.  

In practice, we measure the typical radial loss landscape in the range of $\snr$ from 100 dB to 0 dB, at an increment of 4 dB, perturbed by 
$\Delta \vw=10^\frac{-\snr}{20}\norm{\vw}\hat\ve$ . 
Measurements are repeated 3 times with independently sampled $\hat\ve$ and the mean is reported for each $\ell_\snr, \snr \in \{ 100-4k \}_{k=0}^{25}$. 

\begin{figure*}[!ht]
  \centering
  \includegraphics[scale=1.0]{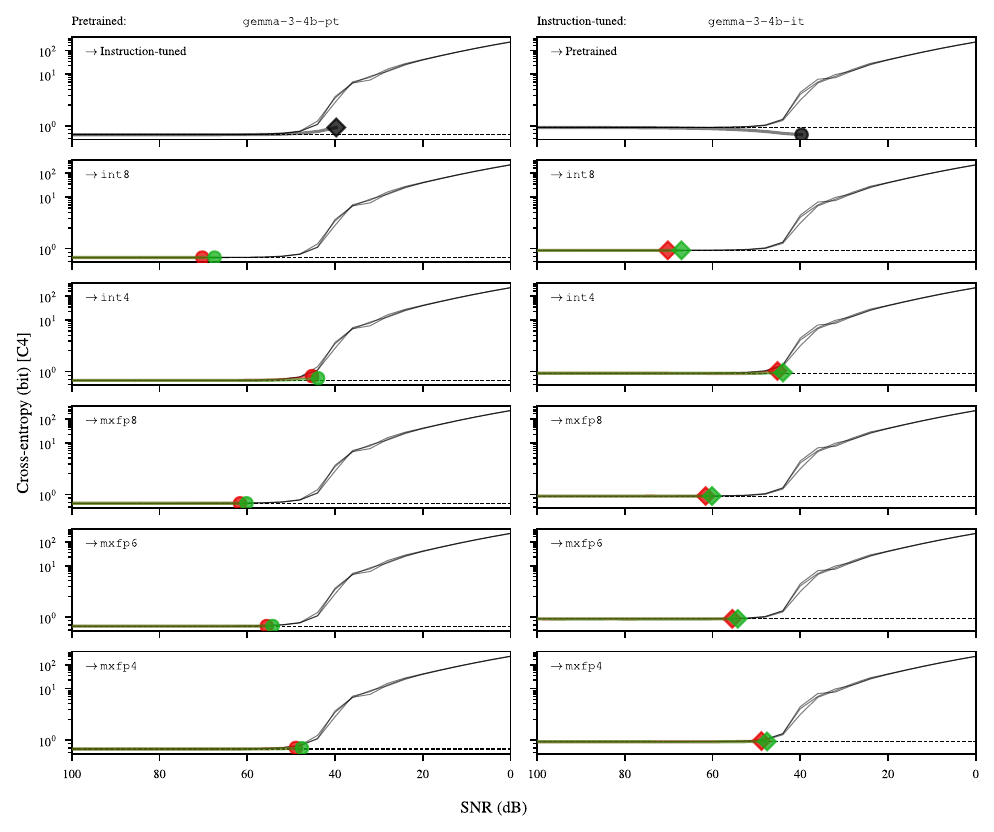}
  \caption{
  \textbf{Linear interpolation between model weights shows that instruction-tuning follows a special, flatter, path distinct from typical radial perturbations, while quantization remains largely within the original loss basin.}
  Using \texttt{gemma-3-4b-pt} (\fp{\pt}) and its instruction-tuned counterpart \texttt{gemma-3-4b-it} (\fp{\itu}) as an example, we plot the linearly interpolated loss landscape (thick lines) between pretrained and instruction-tuned (\fp{\pt}$\rightarrow$\fp{\itu} top-left, \fp{\itu}$\rightarrow$\fp{\pt} top-right) and between full-precision and quantized model weights (\fp{\pt} $\rightarrow$  \{\rtn{\pt}, \gptq{\pt}\} lower-left rows, \fp{\itu} $\rightarrow$ \{\rtn{\itu}, \gptq{\itu}\} lower-right rows).  
  The typical radial loss landscapes (3 thin gray lines) are shown for comparison. 
  }
  \label{fig:interp}
\end{figure*}

\subsection{Predictive model}
\label{sec:methods-predictive-model}

Given a specific LLM, denote a downstream task performance by $\pi(\vw)$ as a function of weights $\vw$; $\pi: \sR^N \rightarrow [0, 1]$. 

The key question of this work is, for a certain set of weight values $\vw$, how precisely $\pi(\vw)$ can be predicted from measuring $\ell_\infty(\vw)$, and how much more precisely can additional measurements of $\ell_{\snr<\infty}(\vw)$ contribute to the prediction.  

To put it down formally, we attempt to fit two predictive models, \emph{i.e.} $\hat \pi_0 (\vw)$ based on $\ell_\infty$, and $\hat \pi (\vw)$ based on $\ell_\infty$ as well as many measurements of $\ell_{\snr<\infty}$; the predictions are to be compared against observed ground truth $\pi(\vw)$. 

We choose a simple generalized linear formulation for the models, 
\begin{equation}
    \hat \pi_0 (\vw) = \sigma \left( \alpha_0 + \beta_0^\infty \ell_\infty(\vw) \right) 
\end{equation}
and 
\begin{equation}
    \hat \pi (\vw) = \sigma \left( \alpha + \beta^\infty \ell_\infty(\vw)+ \sum_{\snr} \beta^\snr \ell_\snr (\vw) \right) ,
\end{equation}
where $\sigma$ is the sigmoid function, $\snr \in \{ 100-4k \}_{k=0}^{25}$, and $\alpha$'s and $\beta$'s are the parameters, \emph{i.e.} intercept and coefficients of the linear model.
The predictive models are fitted by ridge regression with automatic hyperparameter tuning, by means of \texttt{Scikit-learn} \citep{scikit-learn}. 
Quality of the predictive models are assessed by \emph{mean-square error},  $\mse(\hat\pi_0, \pi)$ and $\mse(\hat\pi, \pi)$, also using \texttt{Scikit-learn}.



%% file: results.tex
\section{Results}
\label{sec:results}

We publish source code for reproduction of experiments, analysis and visualizations at \url{https://github.com/axelera-ai-hub/research.llm-loss-landscape}.  

\subsection{Pretraining loss does not predict downstream task performance}

We first show that instruction-tuning and post-training quantization indeed lead to low predictability in downstream task performances. 

For all Gemma 3 models, either pretrained or instruction-tuned, as well as their quantized versions, in Figure~\ref{fig:scatter} we plot task performance metrics against pretraining loss values.  
Despite a general negative correlation between task accuracies and the pretraining loss, there is a substantial dispersion of the scattered points.  
Most notably, instruction-tuning (highlighted by yellow dotted lines in Figure~\ref{fig:scatter}), and weight quantization (highlighted by blue dotted lines) to a lesser degree, move data points on a shallower, or sometimes even positive, slope than the general negative correlation.

\begin{figure*}[!h]
  \centering
  \includegraphics[scale=1.0]{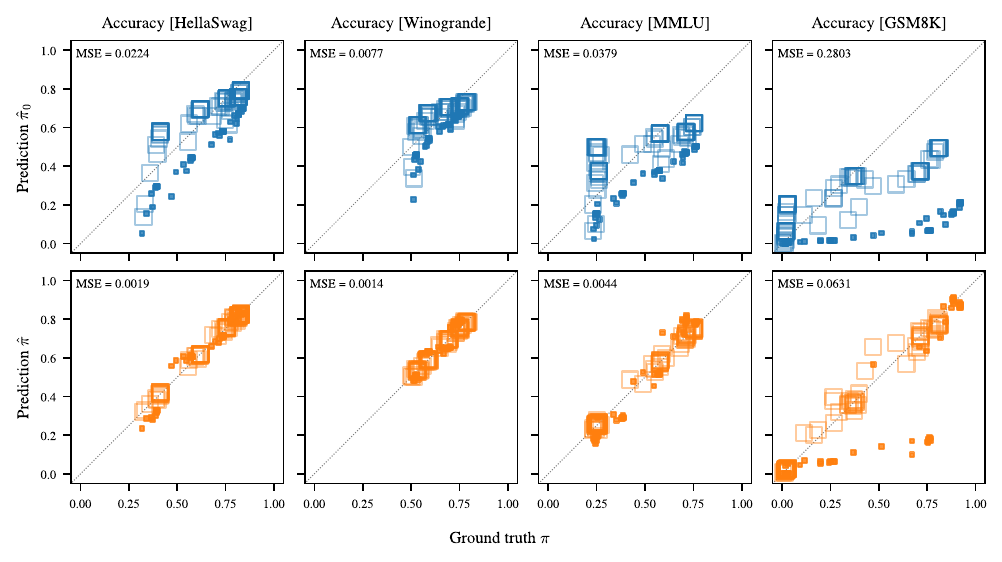}
  \caption{
  \textbf{Using radial loss landscape features ($\hat \pi$) improves prediction of instruction-tuned performance over pretraining loss alone ($\hat \pi_0$) (Experiment~A on Gemma 3 family)}.
  Top row: the null model based only on pretraining loss value $\hat \pi_0$; bottom row: the full model based on typical loss landscape $\hat \pi$.  
  Fitting data points are represented by large hollow squares ($\lgwhtsquare$), and test data points in small solid squares ($\smblksquare$).
  Test $\mse$ values are labeled as insets to the panels.
  }
  \label{fig:prediction-a}
\end{figure*}

\begin{figure*}[!h]
  \centering
  \includegraphics[scale=1.0]{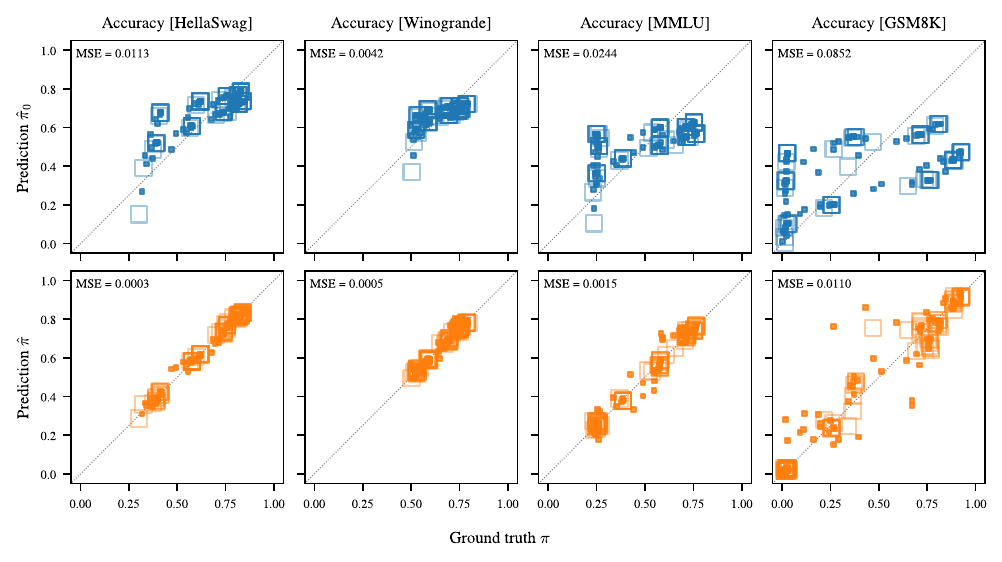}
  \caption{
  \textbf{Using radial loss landscape features ($\hat \pi$) improves prediction of quantized model performance over pretraining loss alone ($\hat \pi_0$) (Experiment~B on Gemma 3 family).}
  Conventions consistent with Figure~\ref{fig:prediction-a}. 
  }
  \label{fig:prediction-b}
\end{figure*}

\begin{figure}[!ht]
  \centering
  \includegraphics[scale=1.0]{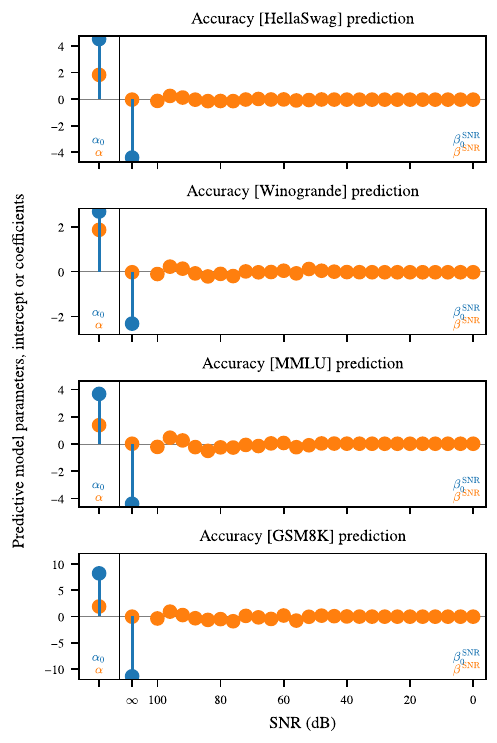}
  \caption{
  \textbf{Experiment~A on Gemma 3 family: fitted predictive model parameters.}
  The linear parameters intercept ($\alpha$'s, left) and coefficients ($\beta$'s, right) resulting from the model fitting. 
  The color encodes models $\hat \pi_0$ and $\hat \pi$, consistent with Figures~\ref{fig:prediction-a},\ref{fig:prediction-b}. 
  }
  \label{fig:features-a}
\end{figure}

\begin{figure}[!ht]
  \centering
  \includegraphics[scale=1.0]{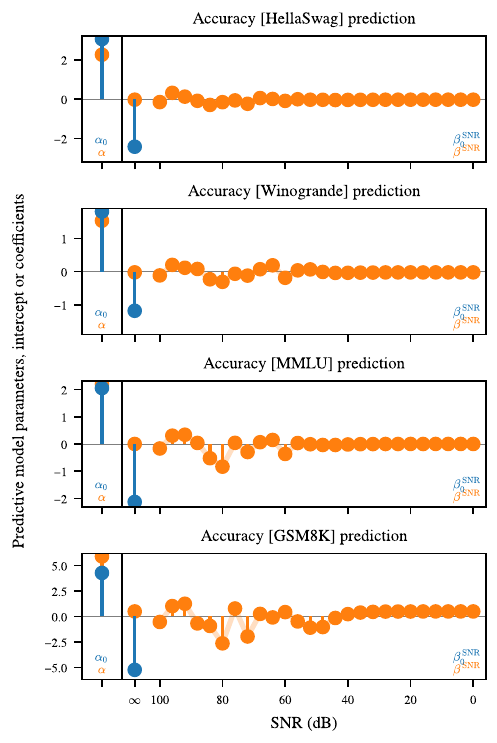}
  \caption{
  \textbf{Experiment~B on Gemma 3 family: fitted predictive model parameters.}
  Conventions consistent with Figure~\ref{fig:features-a}.
  }
  \label{fig:features-b}
\end{figure}

\subsection{Typical radial loss landscape}
\label{subsec:typical-loss-landscape}

Next, we set to characterize the local loss landscape of a given set of model weights $\vw$ beyond its pretraining loss $\ell(\vw)$.  
This requires empirical measurements of the pretraining loss upon small weight perturbations $\ell(\vw + \Delta \vw)$.  
A popular approach is to identify parameters of an analytical formulation such as the truncated Taylor expansion~\citep{lecun1989optimal, dong2019hawq, frantar2022gptq}, $\ell(\vw + \Delta \vw) \approx \ell(\vw) + \vg \transpose \Delta\vw + \frac 1 2 \Delta\vw \transpose \mH \Delta\vw$, where $\vg$ and $\mH$ are gradient and Hessian, respectively. 
Tractable algorithms exist to characterize the Hessian spectrum for moderately sized deep neural networks~\citep{yao2020pyhessianneuralnetworkslens, ghorbani2019investigation, papyan2018full}, but it becomes computationally prohibitive and numerically unstable for modern LLMs.  
Here we employ a different approach, as described in Section~\ref{sec:methods-typical-radial-loss-landscape}.  

The loss landscape of trained deep neural networks is known to have a remarkable property: the Hessian spectrum has a dominantly high dimensional subspace forming a bulk~\citep{sagun2016eigenvalues, sagun2017empirical, ghorbani2019investigation}.
This means that the second-order loss profile along any random low dimensional subspace is statistically highly similar; here we further show empirically (Figures~\ref{fig:typical-radial-loss-landscape},\ref{fig:typical-radial-loss-landscape-pertub},\ref{fig:interp}) that this statistical typicality goes beyond the 2nd order, essentially making the local loss landscape highly radially symmetric.  
As such, the typical loss landscape to arbitrarily high orders can be cheaply measured by random radial perturbation and forward-only computation, though the low dimensional space at both ends of the Hessian spectrum remains elusive.  

We show that the statistical typicality of radial loss landscape holds across models (Figure~\ref{fig:typical-radial-loss-landscape}) and their perturbed versions in the neighborhood of parameter space (Figure~\ref{fig:typical-radial-loss-landscape-pertub}).  

\subsection{Instruction-tuning and quantization-induced drifts in loss landscape}

We then ask how the drifts in parameter space due to instruction-tuning and weight quantization compare to the typical loss landscape.  
To answer this question, we mapped pretraining loss along the linear segment connecting the weight values at the two ends of each drift (Figure~\ref{fig:interp}).
The pretrained and instruction-tuned weights are further away from each other than a typical quantized set of weights is to its full-precision counterpart.  
Notably, instruction-tuning tends to wander along a highly atypical path (\emph{i.e.} one that is significantly different from the typical radial loss landscape) in the local loss landscape, whereas quantization (and also GPTQ afterwards) usually stays within the local loss basin following a typical path.   

Since these drifted parameter values after instruction-tuning or weight quantization are qualitatively similar to each other, while having quantitatively unique typical loss landscapes, we question how much information contained in their shapes is useful in predicting downstream task performances, in addition to the pretraining loss value.   

\subsection{Predicting downstream task performance given typical pretraining loss landscape}
\label{subsec:predictive-model}

To address this question, we fit predictive models $\hat \pi_0$ and $\hat \pi$ (see Section~\ref{sec:methods-predictive-model}) in two experiments.  


In \textbf{Experiment~A}, we take the pretrained models and all quantized versions of them as fitting data (\fp{\pt}, \rtn{\pt}, \gptq{\pt}), and test the models on instruction-tuned models and all their quantized variants (\fp{\itu}, \rtn{\itu}, \gptq{\itu}); this addresses the effect of instruction-tuning. 
In \textbf{Experiment~B}, we take all full-precision models, either pretrained or instruction-tuned, as fitting data (\fp{\pt}, \fp{\itu}), and test the models on all quantized versions derived from them (\rtn{\pt}, \gptq{\pt}, \rtn{\itu}, \gptq{\itu}); this addresses the effect of quantization.  
In both experiments, the fitting set is augmented with randomly perturbed versions of every full-precision model it contains, within a close neighborhood of $\snr \geq \text{50 dB}$ (see Appendix~\ref{app:data-augmentation}): pretrained models in Experiment A, and both pretrained and instruction-tuned models in Experiment B.

We present results of these experiments in Figures~\ref{fig:prediction-a} and \ref{fig:prediction-b}.  
In both experiments, not surprisingly, the null prediction $\hat \pi_0$ based on pretraining loss value only performs poorly.  
The full predictive model $\hat \pi$, substantially improved from $\hat \pi_0$, leading to significantly lower mean-square error ($\mse$), especially in \textbf{Experiment~B}.  
This suggests that the typical local loss landscape does contain material additional information useful in predicting downstream task performances.

Across different tasks, however, there is a notable trend in the accuracy of the predicted $\hat \pi$: the predictive model is much more accurate in predicting simpler task accuracies, but less so in tasks requiring chain-of-thought reasoning, such as GSM8K. 
Though $\hat \pi$ is highly accurate at the extremely high or low ends, significant prediction error resulted at intermediate accuracy values.

Next, we seek to interpret the predictive model parameters.  
They are plotted in Figure~\ref{fig:features-a} for \textbf{Experiment~A}, and in Figure~\ref{fig:features-b} for \textbf{Experiment~B}.  
Note that the linear coefficient parameter $\beta_0^\infty$ (\emph{i.e.} slope in the accuracy-loss relationship) of the null model $\hat \pi_0$ is a dominantly negative value, consistent with the general negative correlation between task performance and pretraining loss.  
But the full model $\hat \pi$ tend to asign significant weights $\beta^\snr$ along the neighborhood in the parameter space.  
Moreover, the features, though not normalized in Figures~\ref{fig:features-a} and \ref{fig:features-b}, appear similar to each other.  
This suggests that this particular linear feature in the radial loss landscape is indeed informative about the downstream tasks, beyond what the pretraining loss value can predict.

\subsection{Predictive models generalize within but not across model families}

Finally, we assess the generality of the predictive models across different LLMs. 
We fit predictive models $\hat \pi_0$ and $\hat \pi$ on small (smaller than 27B) Gemma 3 models and test on 27B Gemma 3 models in \textbf{Experiment~C} (Appendix~\ref{app:predictive-model-scales}), as well as fit on all Gemma 3 models and test on LLMs of other model families in \textbf{Experiment~D} (Appendix~\ref{app:predictive-model-families}). 
Though pretraining loss landscape-based prediction generalizes within a model family, it does not across model families, likely due to significantly different loss landscapes across model families (see Appendix~\ref{app:loss-landscape-model-families}).

%% file: related.tex
\section{Related work}
\label{sec:related_work}


Scaling laws have established pretraining loss as a reliable predictor of LLM performance during pretraining, motivating its widespread use as a proxy for model quality~\citep{kaplan2020scaling, hoffmann2022training}. 
However, recent evidence suggested that the final pretraining loss is an incomplete descriptor of downstream capability.
Early observations were reported in large-scale transformer studies, where downstream quality depends on factors not captured by pretraining loss alone~\citep{tay2021scale}.
Similar work showed that models with nearly identical pretraining loss can exhibit substantially different downstream performance, suggesting implicit optimization biases beyond the loss value itself~\citep{liu2023same}.
More recently, it has been linked to the emergence of language model capabilities~\citep{du2024understanding}, while \citet{chen2026nexus} demonstrated that converging to common minima improves downstream generalization without reducing pretraining loss, suggesting that the geometry of the optimization landscape contains information beyond loss values.
Concurrently, challenging the view that LLM pretraining converge to arbitrary isolated solutions, \citet{gan2026neural} showed that pretrained models are surrounded by dense regions of task-specialized solutions, further highlighting the importance of the local parameter landscape.

A growing body of work has therefore investigated the geometry of the loss landscape as an indicator of generalization.
%
%
In the context of LLMs, prior work has identified basin-like loss landscapes~\citep{chen2025unveiling}, exploited curvature information during fine-tuning~\citep{bach2025curvature}, and proposed optimization methods that explicitly seek flatter solutions, such as Flat-LoRA~\citep{li2024flat}, to improve model robustness and generalization.
More broadly, \citet{reizinger2024position} argued that understanding LLM behavior requires moving beyond statistical generalization metrics alone toward mechanistic properties of the learned representations.

%% file: discussions.tex
\section{Discussion}
\label{sec:discussion}

In this work, we show, by a data-driven approach, that the easy-to-measure typical pretraining loss landscape of LLMs contain significant information predictive of downstream task performances after instruction-tuning and post-training quantization.  
Since these post-training procedure usually lack an explicit optimization objective, such quantitative loss landscape features might potentially be used as a regularizer to encourage better task performance in gradient-based optimization.  
Key limitations of this approach are, however, (a) reduced effectiveness when the task is based on substantial chain-of-thought reasoning, and (b) lack of generality across model families.

%% file: appendices.tex
\newpage
\clearpage
\appendix

\section{Data augmentation for fitting predictive models}
\label{app:data-augmentation}

Because of the numerous data types and the post-training quantization procedure, like GPTQ, we have more empirical loss landscape measurement examples to fit the predictive models for quantized models than for full-precision models.
To make the models generalize better on full-precision models, whenever data for a full-precision enter the fitting set, we also include a number of randomly perturbed full-precision weights; specifically, these include an independent radial perturbation of $\snr$ at 100, 90, 80, 70, 60 and 50 dB. 

\begin{figure}[p]
  \centering
  \includegraphics[scale=1.0]{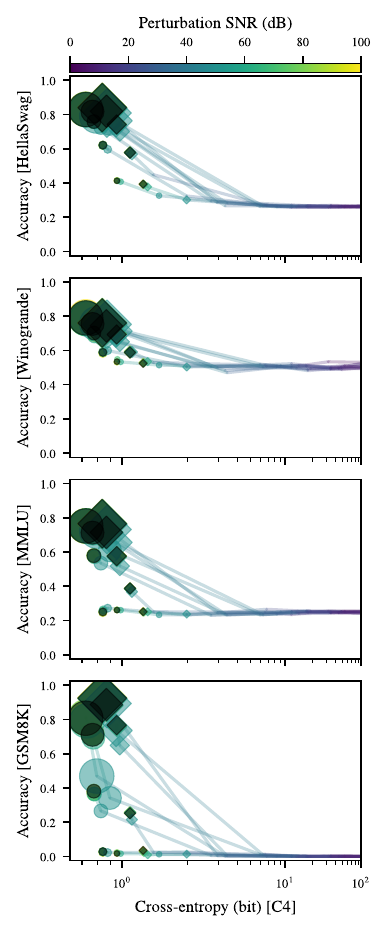}
  \caption{
  \textbf{Random perturbation in the neighborhood of the parameter space results in changes in pretraining loss and in task accuracies.  }
  All 10 Gemma 3 models are analyzed; symbols consistent with Figure~\ref{fig:scatter}.  
  From the original weights (black symbols), the colored lines track changes resulting from random perturbation, color encoding magnitude of perturbation.  
  Colored symbols represent those perturbed states in a close neighborhood ($\snr \geq \text{50 dB}$), which are included in the fitting data of the predictive models.
  }
  \label{fig:scatter_2}
\end{figure}

In Figure~\ref{fig:scatter_2} we show how random perturbations to full-precision models
alter pretraining loss and downstream task performances, which fall in comparable ranges of those induced by post-training quantization (Figure~\ref{fig:scatter}).  

\section{Typical radial loss landscape across model families}
\label{app:loss-landscape-model-families}

\begin{figure*}[!t]
  \centering
  \includegraphics[scale=1.0]{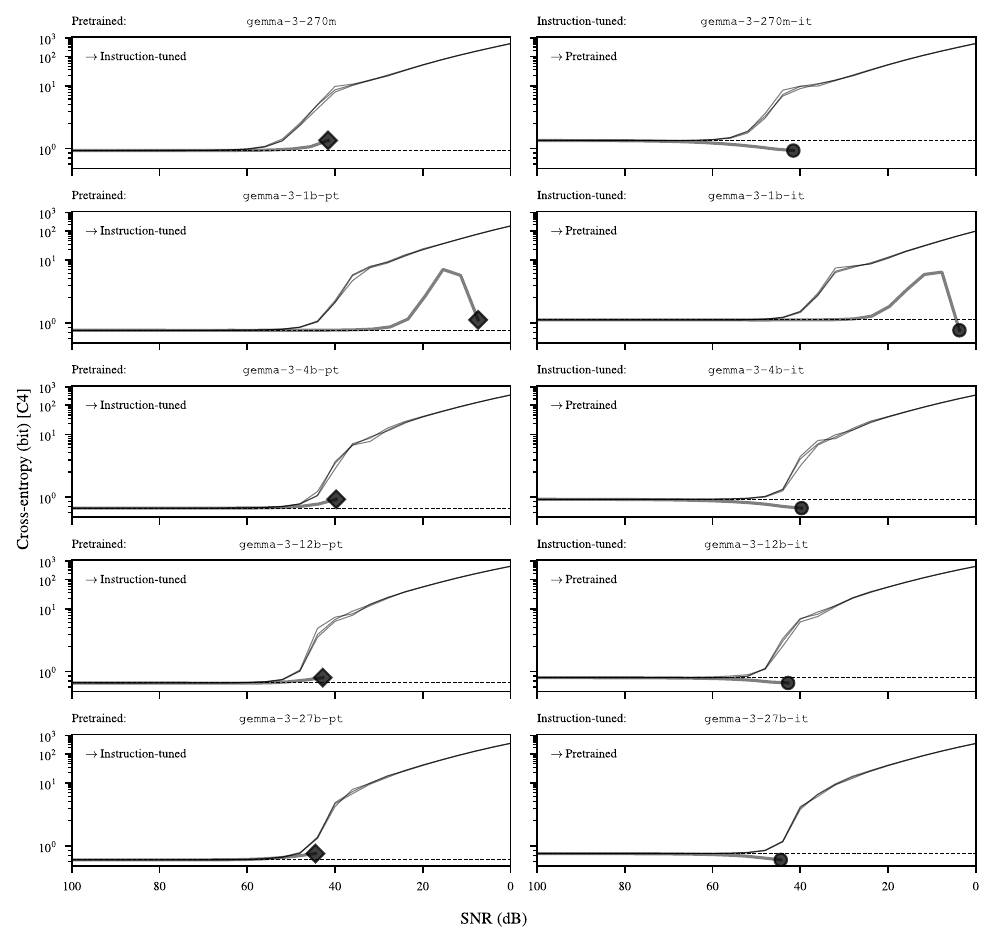}
  \caption{
  \textbf{Typical and interpolated pretraining loss landscape for the entire Gemma 3 family. }
  Convention consistent with the top row of Figure~\ref{fig:interp}.  
  }
  \label{fig:loss-landscape-family-gemma-3}
\end{figure*}

Since in the main text we use only medium-sized \texttt{gemma-3-4b-pt} and \texttt{gemma-3-4b-it} as examples (Figure~\ref{fig:interp}), here we plot in Figure~\ref{fig:loss-landscape-family-gemma-3} the typical loss landscape in comparison with the interpolation between pretrained and instruction-tuned weights for all 10 models in the Gemma 3 family. 
At all model scales, instruction-tuning resulted in a similar drift in parameter space, at about 40-50 dB of $\snr$, with the exception of \texttt{gemma-3-1b-pt} and \texttt{gemma-3-1b-it}, that are outstandingly distant from each other, and also having a significant loss ridge in between the pretraining loss landscape.  
This suggests that the released \texttt{gemma-3-1b-pt} and \texttt{gemma-3-1b-it} might have originated from two distinct initializations of pretraining.  

\begin{figure*}[!t]
  \centering
  \includegraphics[scale=1.0]{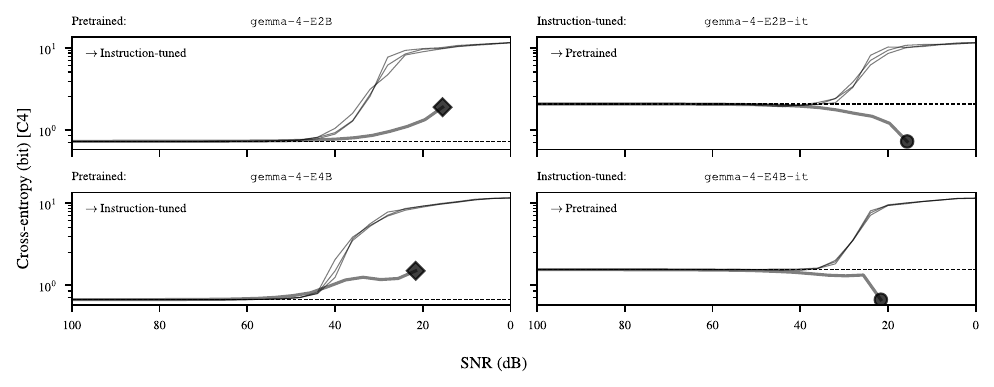}
  \caption{
  \textbf{Typical and interpolated pretraining loss landscape for two small Gemma 4 models.}
  Convention consistent with Figure~\ref{fig:loss-landscape-family-gemma-3}.
  }
  \label{fig:loss-landscape-family-gemma-4}
\end{figure*}

\begin{figure*}[!t]
  \centering
  \includegraphics[scale=1.0]{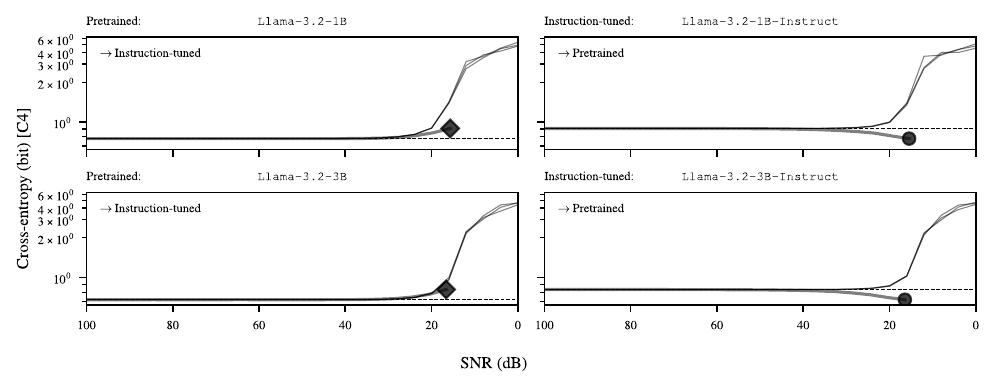}
  \caption{
  \textbf{Typical and interpolated pretraining loss landscape for two small Llama 3.2 models.}
  Convention consistent with Figure~\ref{fig:loss-landscape-family-gemma-3}.
  }
  \label{fig:loss-landscape-family-llama-3}
\end{figure*}

In addition, we make further plots for a number of models from other model families, namely Gemma 4 (Figure~\ref{fig:loss-landscape-family-gemma-4}) and Llama 3.2 (Figure~\ref{fig:loss-landscape-family-llama-3}).  
Though the radial symmetry of typical loss landscapes consistently hold across all models in different families, their shapes, as well as the relative displacements between the pretrained and instruction-tuned parameters, differ significantly in the parameter space.

\section{Generality across model scales in the same family}
\label{app:predictive-model-scales}

Next, we ask whether the predictive models generalize across model scales.  

\begin{figure*}[!tp]
  \centering
  \includegraphics[scale=1.0]{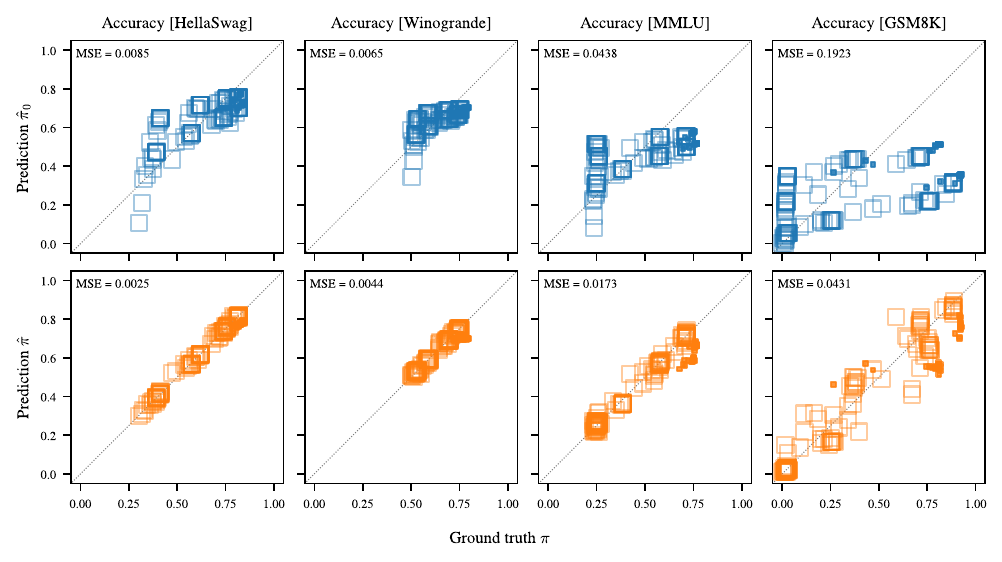}
  \caption{
  \textbf{Experiment~C: given all Gemma 3 models under 27B, predict those of 27B.}
  Conventions consistent with Figure~\ref{fig:prediction-a}. 
  }
  \label{fig:prediction-d}
\end{figure*}

To address this question, we conduct one more experiment similar to those described in Section~\ref{subsec:predictive-model}. 
In \textbf{Experiment~C}, we fit a predictive model on all variants of Gemma 3 models under 27B, and test on all variants of \texttt{gemma-3-27b-pt} and \texttt{gemma-3-27b-it}. 
Results on goodness of fit are presented in Figures~\ref{fig:prediction-d}.  
This suggests that the predictive loss landscape features extracted from small models are generalizable to large models in the same family.  
This extrapolation in model scale also presents practical value of the predictive model because a successful prediction from evaluating only smaller models without more expensive evaluation of larger models is desirable. 

\section{Lack of generality across model families}
\label{app:predictive-model-families}

Finally, we ask whether the predictive models trained on pretraining loss landscapes of one model family can generalize to another.

\begin{figure*}[!tp]
  \centering
  \includegraphics[scale=1.0]{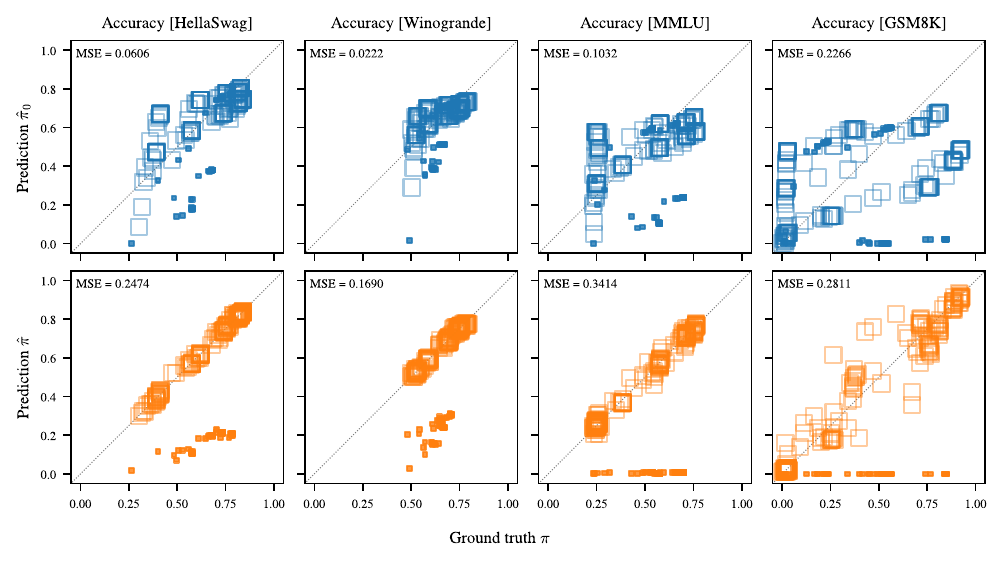}
  \caption{
  \textbf{Experiment~D1: given all Gemma 3 models, predict Gemma 4 models.}
  Conventions consistent with Figure~\ref{fig:prediction-a}. 
  }
  \label{fig:prediction-c1}
\end{figure*}

\begin{figure*}[!tp]
  \centering
  \includegraphics[scale=1.0]{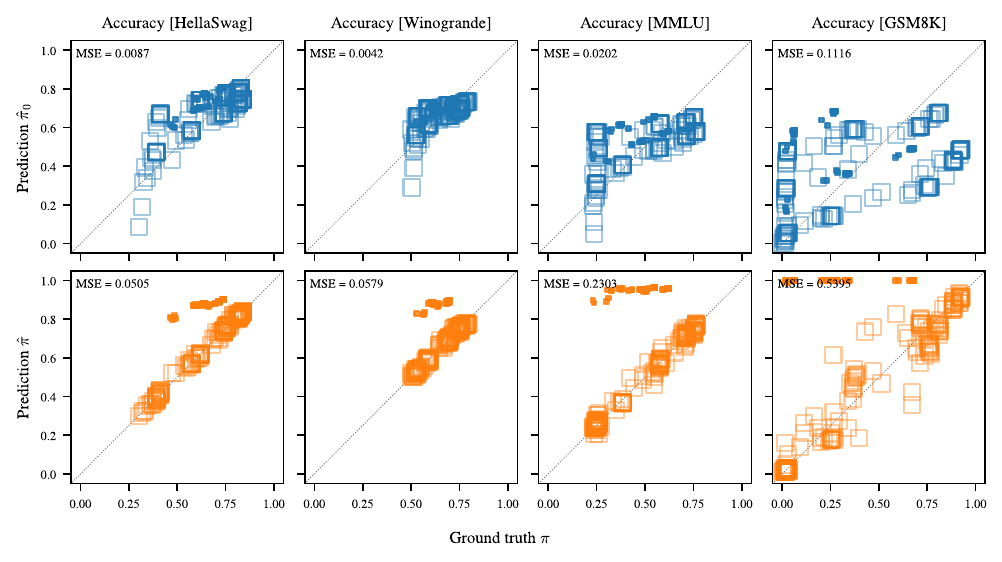}
  \caption{
  \textbf{Experiment~D2: given all Gemma 3 models, predict Llama 3.2 models.}
  Conventions consistent with Figure~\ref{fig:prediction-a}. 
  }
  \label{fig:prediction-c2}
\end{figure*}

To address this question, we conduct two further experiments similar to those described in Section~\ref{subsec:predictive-model}.  
In \textbf{Experiment~D1}, we fit predictive models on all Gemma 3 models, both pretrained and instruction-tuned, as well as all quantized versions thereof, and test on all those variants of small Gemma 4 model, \texttt{gemma-4-E2B}, \texttt{gemma-4-E2B-it}, \texttt{gemma-4-E4B} and \texttt{gemma-4-E4B-it}.  
In \textbf{Experiment~D2}, we apply the same fitted model as in \textbf{Experiment~D1} to testing on all variants of small Llama 3.2 models, \texttt{Llama-3.2-1B}, \texttt{Llama-3.2-1B-Instruct}, \texttt{Llama-3.2-3B} and \texttt{Llama-3.2-3B-Instruct}. 
Results on goodness of fit are presented in Figures~\ref{fig:prediction-c1} and \ref{fig:prediction-c2}. 
Clearly, the predictive models do not generalize across model families.  
This is not surprising since the typical loss landscapes have uniquely distinct shapes across different model families (Appendix~\ref{app:loss-landscape-model-families}).

